\documentclass[11pt]{article}
\usepackage[final]{acl}
\usepackage{times}
\usepackage{latexsym}
\usepackage[T1]{fontenc}
\usepackage[utf8]{inputenc}
\usepackage{microtype}
\usepackage{inconsolata}
\usepackage{graphicx}
\usepackage{booktabs}
\usepackage{array}
\usepackage{amssymb}
\usepackage{stmaryrd}
\usepackage{xcolor}
\usepackage{colortbl}
\usepackage{enumitem}
\usepackage{amsmath}
\usepackage{tikz}
\usetikzlibrary{shadows,arrows.meta,shapes.geometric}
\usepackage{capt-of}
\usepackage{pgfplots}
\usepackage[most]{tcolorbox}
\pgfplotsset{compat=1.18}
\newcommand{\sys}{MedNav}

\definecolor{mnaccent}{HTML}{0A74A6}
\definecolor{mnwarn}{HTML}{B0640A}
\definecolor{mncommercial}{HTML}{FFF3CC}
\definecolor{mnacademic}{HTML}{E3EEFA}
\definecolor{mnours}{HTML}{E2F3E5}
\tikzset{mnbadge/.style={circle, fill=mnaccent, text=white, inner sep=0pt, minimum size=3.6mm,
  font=\sffamily\bfseries\scriptsize, draw=white, line width=0.6pt},
  mnq/.style={mnbadge, fill=mnwarn}}
\DeclareRobustCommand{\co}[1]{\tikz[baseline=(c.base)]\node[mnbadge, minimum size=3.3mm](c){#1};}

\title{\sys{}: Grounding LLM Agents in Executable Guideline Graphs\\for Surgical Procedure Coding}
\author{Amir Aghdam \quad Shawn Bonk \quad Mahdi Alizadeh \\
  Jefferson Health, Philadelphia, PA, USA \\
  \texttt{\{amir.aghdam,\,shawn.bonk,\,mahdi.alizadeh\}@jefferson.edu}}
\begin{document}
\twocolumn[{%
\renewcommand\twocolumn[1][]{#1}%
\maketitle
\begin{center}
\resizebox{0.82\textwidth}{!}{%
\begin{tikzpicture}[
  zoom/.style={-{Stealth[length=2.2mm,width=1.6mm]}, mnaccent, line width=0.8pt, rounded corners=5pt},
  halo/.style={white, line width=3.2pt, rounded corners=5pt}]
\node[anchor=south west, inner sep=0] (ws) at (0,0) {\includegraphics[width=\textwidth]{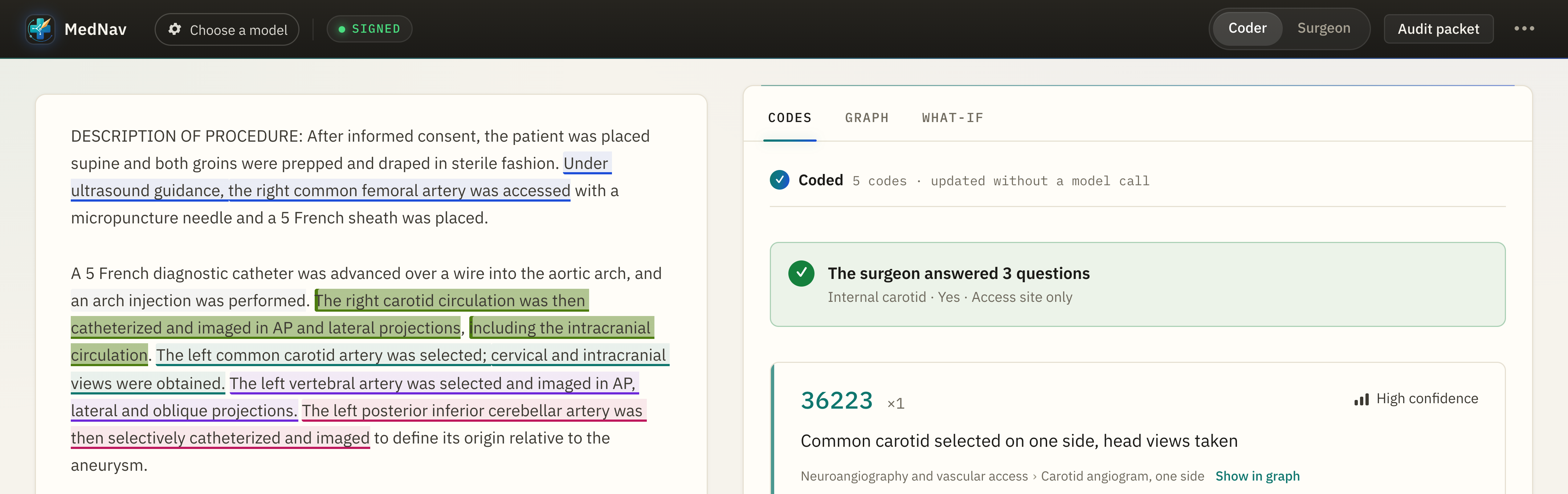}};
\begin{scope}[x={(ws.south east)}, y={(ws.north west)}]
  \node[anchor=north west, inner sep=0] (g) at (0.0,-0.16) {\includegraphics[width=0.585\textwidth]{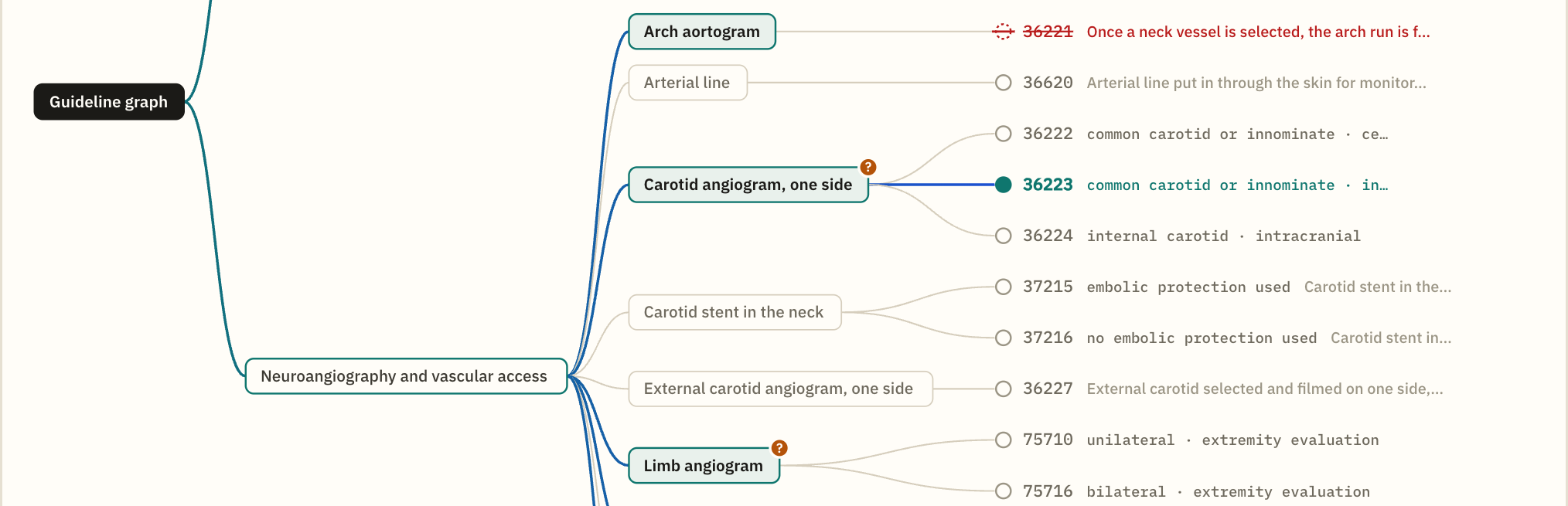}};
  \node[anchor=north east, inner sep=0] (q) at (1.0,-0.16) {\includegraphics[width=0.385\textwidth]{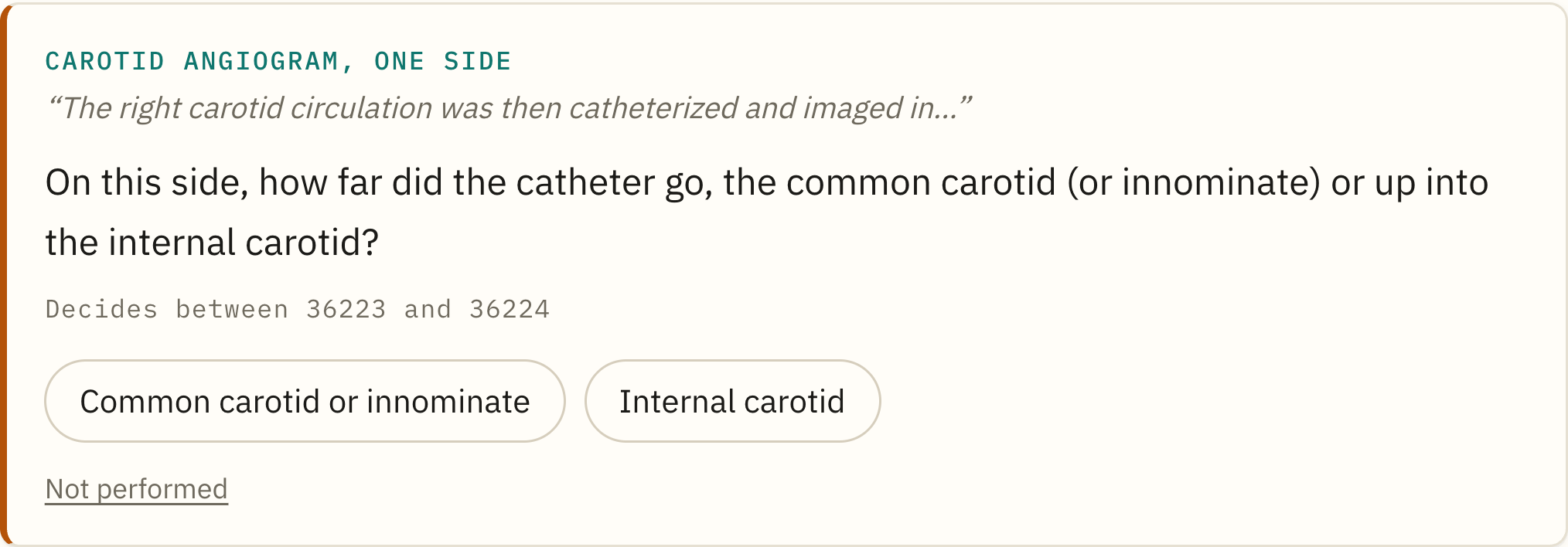}};
  \draw[black!30, line width=0.4pt] (0,-0.08) -- (1,-0.08);
  \node[fill=white, inner xsep=5pt, font=\scriptsize\itshape, text=black!65] at (0.22,-0.08)
    {Zoomed views at the first decision, before the surgeon answers};
  \draw[black!20, line width=0.4pt] ([xshift=0.0145\textwidth]g.north east) -- ([xshift=0.0145\textwidth]g.south east);
  \draw[halo] (0.5531,0.7338) -- (0.5531,0.7118) -- (0.462,0.7118) -- (0.462,-0.145);
  \draw[zoom] (0.5531,0.7338) -- (0.5531,0.7118) -- (0.462,0.7118) -- (0.462,-0.145);
  \draw[halo] (0.8445,0.8816) -- (0.8445,0.800) -- (0.989,0.800) -- (0.989,-0.145);
  \draw[zoom] (0.8445,0.8816) -- (0.8445,0.800) -- (0.989,0.800) -- (0.989,-0.145);
  \node[mnbadge] at (0.0340,0.6425) {2};
  \node[mnbadge] at (0.6439,0.7638) {4};
  \node[mnbadge] at (0.7545,0.9416) {5};
  \node[mnbadge] at (0.9576,1.0066) {6};
\end{scope}
\node[mnbadge] at ([xshift=6pt, yshift=-6pt]g.north west) {1};
\node[mnbadge] at ([xshift=-1pt, yshift=1pt]q.north west) {3};
\end{tikzpicture}}
\captionof{figure}{\sys{} on a synthetic cerebral angiogram note, after the surgeon answered its questions. Where the note omitted a deciding fact, such as which carotid branch the catheter reached, \sys{} asked instead of guessing, and each one-tap answer re-ran the executor without a model call. \co{1}~Navigation path; \co{2}~quoted evidence; \co{3}~the question deciding 36223 vs.\ 36224; \co{4}~what-if; \co{5}~coder/surgeon switch; \co{6}~audit packet.}
\label{fig:teaser}
\end{center}

}]
\begin{abstract}
Procedure coding turns each operative note into Current Procedural Terminology (CPT) codes that determine reimbursement and compliance, so every code must follow from documented facts and obey interacting billing rules that change every year.
We present \sys{}, which grounds large language model (LLM) reasoning in an executable knowledge graph compiled from coding guidelines.
The LLM acts as an agent that can only navigate the graph through tools, quoting the note for each fact it records; a deterministic executor selects the codes, enforces every encoded rule, and asks the surgeon a targeted question wherever a deciding fact remains unresolved.
A clinical workspace shows coders the navigation path as a reviewable reasoning trace and lets surgeons answer questions with one tap; the graph works with any compatible LLM without fine-tuning.
On 1{,}965 real operative notes from Jefferson Health neurosurgery, with four open-weight models served on-premise, \sys{} improves micro-F1 over retrieval augmentation by 3.9 to 25.0 points, reaching 74.6, with no NCCI, add-on, or unit-limit violations, and once an oracle answers its questions from the billed codes, its output includes every billed code for up to 71\% of notes.
\sys{} is open source and planned for deployment at Jefferson Health.\\
\textbf{Code and demo:}\\
\mbox{\href{https://amir-aghdam.github.io/MedNav/}{\nolinkurl{amir-aghdam.github.io/MedNav}}}
\end{abstract}

\section{Introduction}
\label{sec:intro}

Every procedure a surgeon performs in the United States is reported through Current Procedural Terminology (CPT), a vocabulary of five-digit codes maintained by the American Medical Association \citep{ama2026cpt}.
The codes on an operative note decide what the hospital and surgeon are paid and form the administrative record behind quality reporting, utilization review, and outcomes research \citep{cms2026pfs,kazberouk2015validation}.
A missed code loses payment for work that was done; an unsupported code is a compliance risk.
Certified coders assign the codes by hand, often querying the surgeon days later about details the note omits, and the workforce is in short supply \citep{lubell2026coders}.
Automation promises faster, more consistent coding, but only if every code can be trusted.

Coding is harder than it looks.
Codes come in families of siblings that differ in a single clinical detail, such as how far a catheter was advanced, which notes do not always record.
Codes also constrain one another through payer rules that are revised every year \citep{cms2026ncci}: a comprehensive procedure \emph{bundles} its component steps, which may not be reported separately; an \emph{add-on} code is valid only with an eligible primary procedure; and \emph{unit limits} cap how often a code may be reported per patient and day.

LLMs extract procedure information from clinical text well, but when they generate codes directly, nothing ties a code to the note or to the rules: a model can produce a plausible code the note does not support, or a code set that breaks a bundling rule, and evaluations of procedure coding report substantial errors \citep{soroush2024poor,roy2025cpt}.
Retrieved guideline passages supply knowledge without making the model apply it consistently, and a fine-tuned model must be retrained whenever the guidelines change.

We therefore separate \emph{reading} from \emph{deciding}.
Reading finds the procedures performed and the facts that decide their codes, each traced to the note, a language problem suited to LLMs; deciding maps those facts to codes under the payer rules and, once the facts are known, has a deterministic answer.
When a deciding fact is missing, the system should ask the surgeon: an angiogram is coded by which artery the catheter reached, which the note may not say.

\sys{} is built on this division (Figure~\ref{fig:teaser}).
Coding guidelines are compiled into an \emph{executable knowledge graph} whose decision tables map documented facts to codes.
An LLM agent \emph{navigates} the graph through a small set of tools, quoting the note for each fact; no action emits a code.
A deterministic executor \emph{decides}: it selects codes, enforces bundling, add-on, and unit rules, and turns every unresolved fact into a targeted question for the surgeon.
In a clinical workspace, surgeons answer with one tap, and coders inspect each code's evidence and export an audit packet.
The same graph serves any LLM without fine-tuning, and a guideline update changes the graph, not the model.
Because every code the graph covers is reachable and siblings are mutually exclusive, we hypothesize that coding quality depends mainly on how well a model navigates the graph, so models stronger at agentic tool use should benefit most.

Our contributions are:
\begin{itemize}[leftmargin=*]
  \item \textbf{Guideline-constrained agentic reasoning:} the LLM only navigates an executable knowledge graph and a deterministic executor decides, so outputs obey the encoded rules and carry a reviewable path.
  \item \textbf{A clinician-facing workspace} that turns missing facts into targeted questions and links each code to its evidence and rules.
  \item \textbf{An evaluation on 1{,}965 real neurosurgical notes} with four open-weight models: \sys{} beats direct prompting and retrieval for every model with no rule violations, and works best with a model built for agentic tool use; the system and a demonstration graph are open source.
\end{itemize}

\section{Related Work}
\label{sec:related}
\begin{figure*}[t]
\centering
\includegraphics[width=0.82\textwidth]{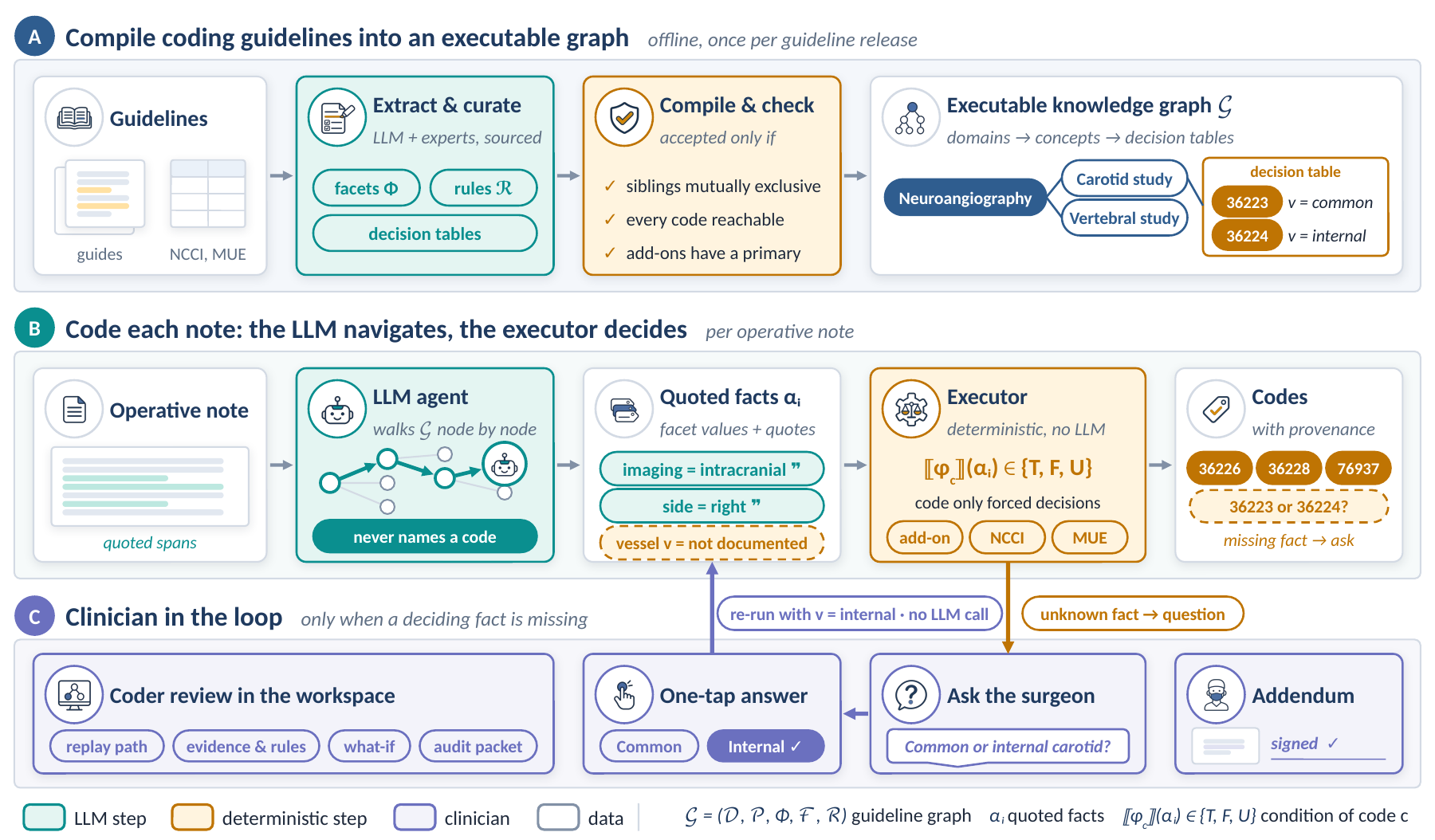}
\caption{\textbf{\sys{} overview.} \textbf{(A)}~Guidelines compile once into an executable graph. \textbf{(B)}~Per note, the LLM walks the graph and quotes facts but never names a code; the executor codes only forced decisions (Eq.~\ref{eq:select}) and enforces the rules. \textbf{(C)}~A missing fact becomes a question (Eq.~\ref{eq:question}), and the answer re-runs the executor with no model call.}
\label{fig:architecture}
\end{figure*}

Commercial coding systems combine language understanding, machine learning, and increasingly LLMs, in some cases with coding rules, linked evidence, and documentation queries, but their models, rules, and evaluations are closed to inspection \citep{nym2026engine,solventum2026encompass,akasa2026coding}.
Open-source systems let a language model emit the codes, aided by hierarchical search \citep{boyle2023automated}, retrieval and tools \citep{kwan2024tools,baksi2024medcoder}, multiple agents \citep{motzfeldt2025codelikehumans}, or verification \citep{yuan2025reliable}; most target ICD diagnosis codes. For procedure codes, CPTCoder repairs mutually exclusive predictions \citep{wang2026cptcoder}, and \citet{longo2026hybrid} pair LLM fact extraction with deterministic NCCI and MUE rules.
Among the open systems we reviewed, none both links its codes to documented evidence and enforces the payer rules, and none reports asking the clinician for what the note leaves out; the commercial systems that combine these capabilities cannot be inspected or reproduced.
\sys{} closes this gap in the spirit of solver-backed reasoning \citep{gao2023pal,pan2023logiclm} and executable guidelines \citep{calvanese2016dmn,deng2026cpgprompt}; to our knowledge, it is the first open-source procedure coding system to combine these properties, released with its interface and a demonstration graph (Table~\ref{tab:features}).

\begin{table}[t]
\centering\small
\setlength{\tabcolsep}{3pt}
\newcommand{\commercial}{\rowcolor{mncommercial}}
\newcommand{\academic}{\rowcolor{mnacademic}}
\newcommand{\ours}{\rowcolor{mnours}}
\begin{tabular}{lcccc}
\toprule
\textit{System} & \textit{Codes} & \textit{Rules} & \textit{Asks} & \textit{Evidence} \\
\midrule
\commercial 360 Encompass & both & edits & \checkmark & \checkmark \\
\commercial Nym & both & \checkmark & n.r. & \checkmark \\
\academic CPTCoder & CPT & partial & n.r. & n.r. \\
\academic \citeauthor{longo2026hybrid} & CPT & \checkmark & n.r. & n.r. \\
\academic Code Like Humans & ICD & \texttimes & n.r. & \checkmark \\
\midrule
\ours \textbf{\sys{}} (ours) & CPT & \checkmark & \checkmark & \checkmark \\
\bottomrule
\end{tabular}
\caption{Systems compared from their public material; shading: commercial (yellow), academic (blue), ours (green). \textit{Rules}: bundling, add-on, or unit rules enforced on the output (edits: shown as prompts; partial: mutual-exclusion repair). \textit{Asks}: queries the clinician. \textit{Evidence}: links decisions to note passages. n.r.: not reported.}
\label{tab:features}
\end{table}

\section{System Architecture}
\label{sec:system}
Figure~\ref{fig:architecture} shows the three parts of \sys{}; implementation and release are in Appendix~\ref{sec:serving}.

\subsection{Executable Knowledge Graph}
\label{sec:graph}
The graph is
\begin{equation}
\mathcal{G}=(\mathcal{D},\mathcal{P},\Phi,\mathcal{F},\mathcal{R}),\qquad F=\{(c,\varphi_c)\}_{c\in C_F},
\label{eq:graph}
\end{equation}
where domains $\mathcal{D}$ group procedure concepts $\mathcal{P}$, each concept links to the code families $\mathcal{F}$ that can report it, and facets $\Phi$ are typed clinical attributes (category, yes/no, count, measurement, or spinal levels). Each family $F$ is a decision table that gives every member code $c\in C_F$ a condition $\varphi_c$, a conjunction of facet tests (Eq.~\ref{eq:graph}). For instance, the concept \emph{carotid angiography} links to a family with $\varphi_{36223}\!: v{=}\text{common}$ and $\varphi_{36224}\!: v{=}\text{internal}$ over the facet $v$, the vessel the catheter reached. Typed rules $\mathcal{R}$ encode add-on eligibility, bundling, unit caps (NCCI and MUE; \citealp{cms2026ncci}), documentation requirements, exclusions, and implied steps; every node and rule cites its guideline source.

\paragraph{Construction and checks.}
Frontier LLMs extract the facets, decision tables, and rules from licensed guideline pages (an AAPC neurosurgery coding guide and the Optum 2024 \emph{Current Procedural Coding Expert}), and the authors review the result against the source pages. The compiler accepts the graph only if it is well-formed, siblings in a family are mutually exclusive, every code is reachable, and every add-on has a reachable primary that no exclusion forbids (Eqs.~\ref{eq:exclusive}--\ref{eq:addon}, Appendix~\ref{app:formal}). The evaluation graph has 199 families over 1{,}144 codes and passes all checks, which establish structural consistency, not clinical completeness.

\begin{figure*}[t]
\centering
\resizebox{0.82\textwidth}{!}{%
\begin{tikzpicture}
\node[anchor=north west, inner sep=0] (q) at (0,0) {\includegraphics[width=0.475\textwidth]{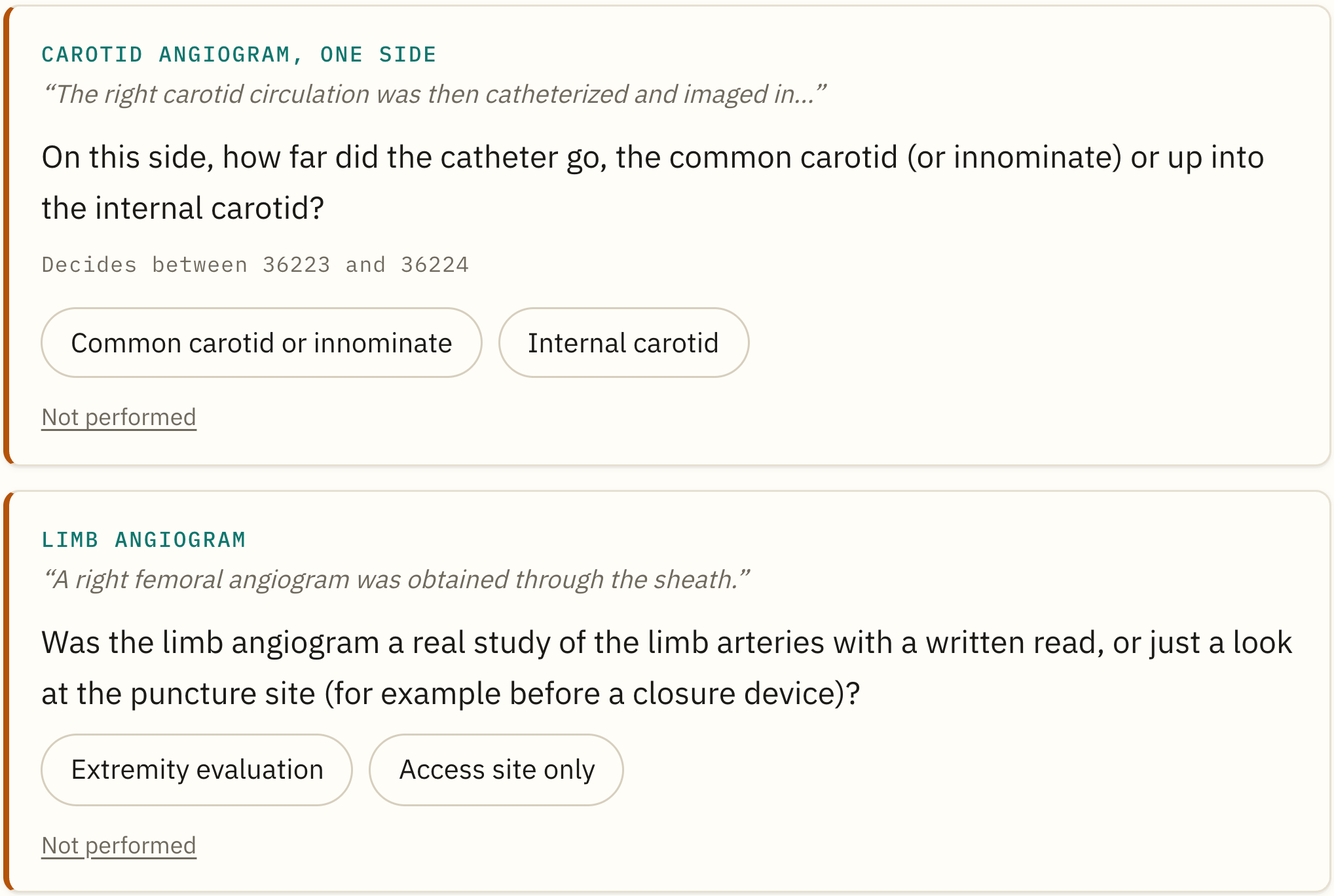}};
\node[anchor=north west, inner sep=0] (w) at ([xshift=0.03\textwidth]q.north east) {\includegraphics[width=0.475\textwidth]{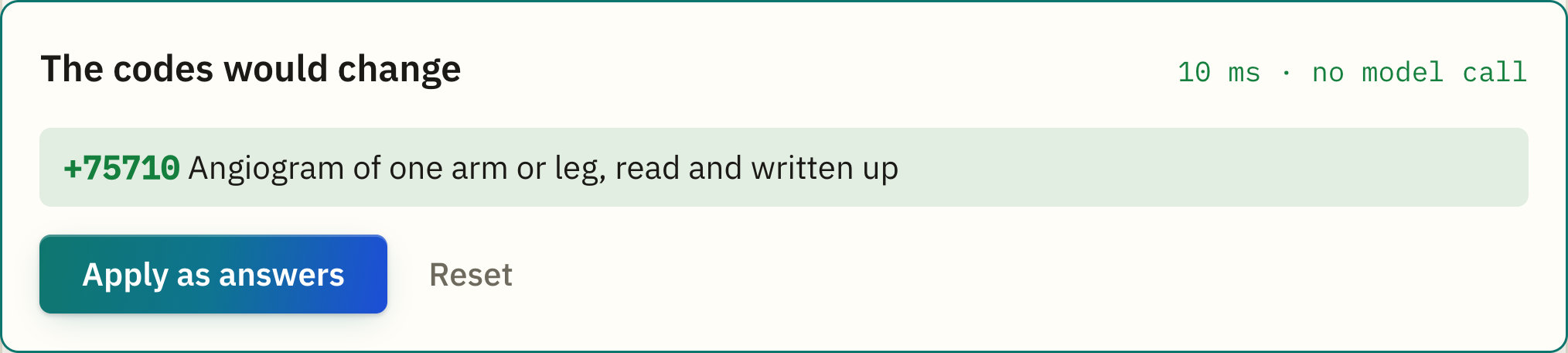}};
\node[anchor=north west, inner sep=0] (a) at ([yshift=-0.025\textwidth]w.south west) {\includegraphics[width=0.475\textwidth]{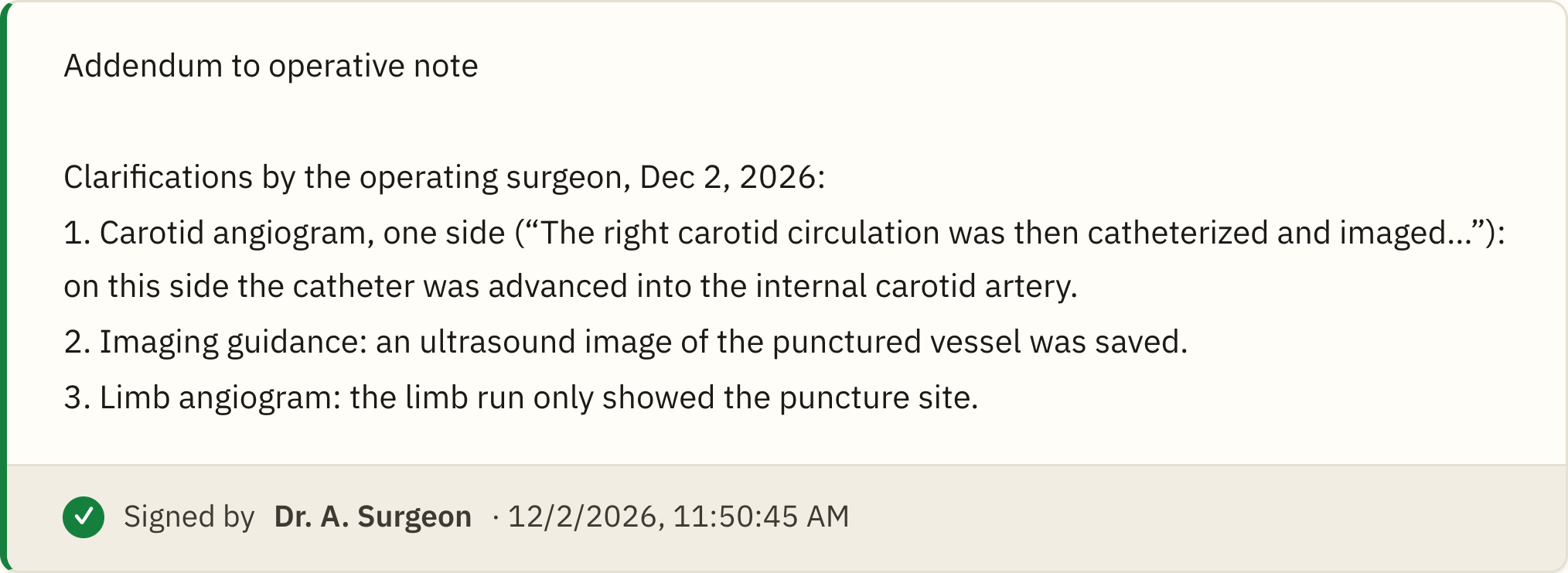}};
\node[mnbadge] at ([xshift=-1pt, yshift=1pt]q.north west) {3};
\node[mnbadge] at ([xshift=-1pt, yshift=1pt]w.north west) {4};
\node[mnbadge] at ([xshift=-1pt, yshift=1pt]a.north west) {5};
\end{tikzpicture}}
\caption{The surgeon's side of the case in Figure~\ref{fig:teaser}. \co{3}~Questions name their procedure, quote the passage, and offer one-tap answers or \emph{Not performed}. \co{4}~What-if: had the femoral run imaged the limb, 75710 would be added. \co{5}~Answers drafted into a signed addendum.}
\label{fig:features}
\end{figure*}
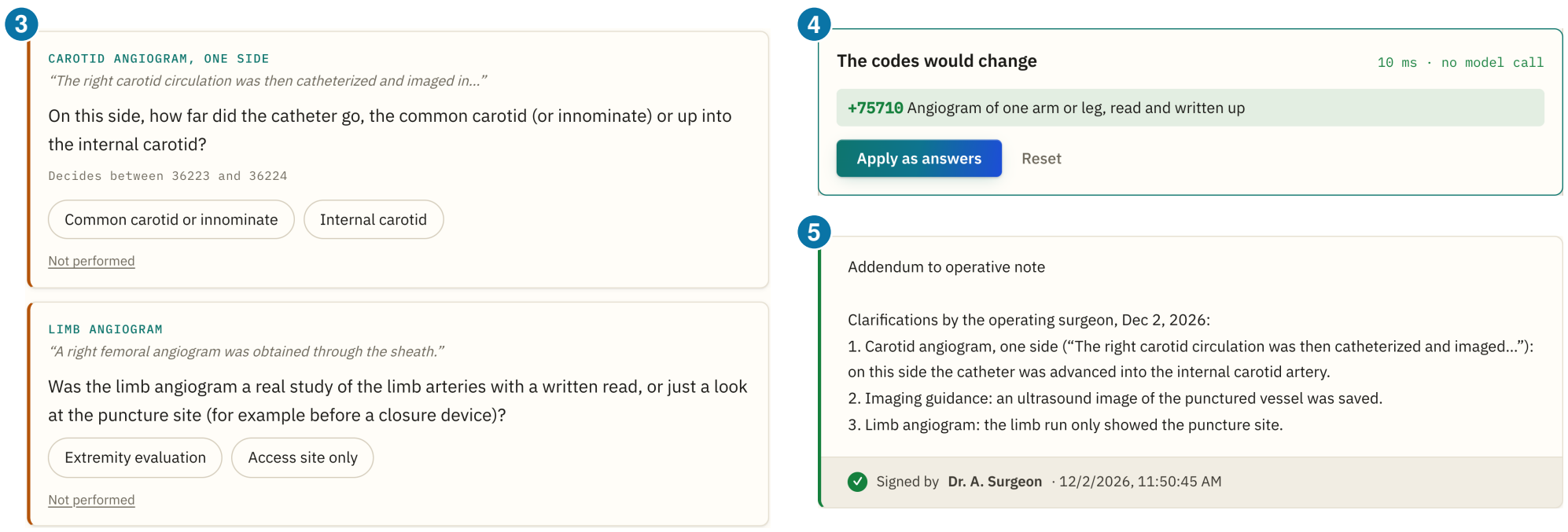

\subsection{Grounded Agentic Navigation}
\label{sec:agent}
The LLM acts only through the tools $\mathcal{T}=\{\textsf{open},\allowbreak\textsf{start},\allowbreak\textsf{facets},\allowbreak\textsf{submit},\allowbreak\textsf{search},\allowbreak\textsf{link},\allowbreak\textsf{finish}\}$, which open graph nodes, start a procedure instance, list its open facets, submit facts, search the note, link a step to an existing procedure, and finish (Table~\ref{tab:tools}). None emits a code. Each turn is one JSON action under grammar-constrained decoding over graph identifiers, and runtime checks reject invalid or irrelevant facet values; planned, aborted, and other surgeons' procedures are not coded.

Each performed procedure is an instance $i$ with its own assignment $\alpha_i$, so two carotid studies are decided independently. A fact is a tuple $(i,\phi,v,o,s)$: facet $\phi$ of instance $i$ has value $v$, with origin $o\in\{\text{quote},\text{answer},\text{default},\text{rule}\}$ and, for quotes, an aligned note span $s$. A quote that cannot be aligned leaves the fact undocumented. Before finishing, the agent must account for every operative sentence not covered by a quote or declared out of scope; if its step budget runs out first, the executor decides from the facts recorded so far. The action sequence is the run's navigation path, a trace coders can replay.

\subsection{Deterministic Executor and Targeted Questions}
\label{sec:executor}
\paragraph{Code selection.}
The executor evaluates each condition in Kleene three-valued logic, $\llbracket\varphi_c\rrbracket(\alpha_i)\in\{\mathsf{T},\mathsf{F},\mathsf{U}\}$; a facet the note leaves open is unknown unless it has an explicit silence default. With $T_F$ and $U_F$ the true and unknown members, a family yields a code only when the decision is forced:
\begin{equation}
\mathrm{code}(F,\alpha_i)=c\iff T_F=\{c\}\ \wedge\ U_F=\emptyset .
\label{eq:select}
\end{equation}

\paragraph{Rule enforcement.}
From the selected codes with units and counted add-ons, $Y_0$, the executor removes rule-breaking codes until nothing changes, $Y_{k+1}=Y_k\setminus\mathrm{rm}(Y_k)$ until $\mathrm{rm}(Y_k)=\emptyset$: unsupported add-ons, encoded exclusions, and non-overridable NCCI conflicts are removed. No pass adds a code, so a fixpoint is reached; MUE and frequency rules then cap units. A conflict a modifier could override becomes a question about distinct services, and a code with an unknown documentation requirement stays at low confidence with a question attached.

\paragraph{Targeted questions.}
When a family still has unknown members ($U_F\neq\emptyset$), \sys{} asks the surgeon instead of guessing, choosing the facet whose worst-case answer leaves the fewest candidates,
\begin{equation}
\phi^*=\arg\min_{\phi}\ \max_{v\in V_\phi}\ \bigl|C(\alpha_i[\phi\leftarrow v])\bigr|,
\label{eq:question}
\end{equation}
where $V_\phi$ is the facet's domain (representative thresholds for numbers) and $C$ the family's codes not yet excluded. Implied steps add a procedure with open facets, so its code is asked about rather than assumed; procedures outside the graph or with contradictory facts go to the coder. Every output stores its facts, spans, rules, and sources, and since the decision is deterministic given the graph, facts, and answers, an answer re-executes in milliseconds without a model call.

\section{User Interface and Walk-through}
\label{sec:usage}

We follow a synthetic cerebral angiogram through the workspace (Figures~\ref{fig:teaser} and~\ref{fig:features}): the note sits on the left, and the right panel adapts to the role.

\paragraph{\co{1} Watch the navigation.}
The graph lights up as the agent opens concepts, records procedures, and quotes facts; a slider replays a finished path step by step, so attendees can explore a prepared run.

\paragraph{\co{2} Check the evidence.}
Hovering a code card highlights its passages in the note; the card lists the code's graph path, rules, and sources, and a review flag, not a calibrated probability, marks codes resting on defaults, rule-derived facts, or open documentation requirements. Codes considered but not reported keep their reasons, such as the arch injection included in the selective studies.

\paragraph{\co{3} Ask the surgeon.}
Before any answer, the case shows four codes and three questions: the right carotid study is uncoded because the note does not say which vessel was selected. The surgeon answers with one tap each: the catheter reached the internal carotid, adding 36224; a permanent ultrasound image was saved, confirming 76937; and the femoral run imaged only the access site, so the limb study is not separately reported. Each answer re-executes the stored facts, and the case reaches its expected five codes.

\paragraph{\co{4}--\co{6} Preview, sign, and export.}
A what-if preview shows how a different fact would change the codes, with the rule behind each removal, and commits nothing until applied. The answers are drafted into an addendum from clinical sentences stored in the graph, which the surgeon edits and signs. One click exports an audit packet with the codes, evidence, rules, sources, timed answers, signed addendum, and graph, prompt, and model versions; it contains the evidence passages but not the note, which it identifies by hash.

\paragraph{Online demo.}
The public demo runs three synthetic cases in the browser: the agent's recorded navigation is replayed, while the executor, questions, what-if, addendum, and audit packet run live. The repository runs the full system on any note with a local or hosted LLM.

\section{Evaluation}
\label{sec:eval}
\begin{table*}[t]
\centering
\small
\setlength{\tabcolsep}{6.5pt}
\newcommand{\answered}{\rowcolor{mnaccent!8}}
\begin{tabular}{llrrrrr}
\toprule
\textit{Model} & \textit{System} & \textit{Precision} & \textit{Recall} & \textit{F1} & \textit{Full coverage} & \textit{Rule violations}\,$\downarrow$ \\
\midrule
gpt-oss-120B & Direct & 10.5 & 8.7 & 9.5 & 2.6 & 10.7 \\
 & RAG & 62.3 & 39.0 & 47.9 & 3.6 & 42.3 \\
 & \sys{} & \textbf{62.9} & \textbf{56.1} & \textbf{59.3} & \textbf{23.1} & \textbf{0.0} \\
\answered & \quad with oracle answers$^{\dagger}$ & 73.3 & 75.6 & 74.4 & 59.4 & 0.0 \\
\addlinespace[1.5pt]
Qwen3-32B & Direct & 4.1 & 4.3 & 4.2 & 0.5 & 28.5 \\
 & RAG & 63.0 & 37.7 & 47.2 & 3.6 & 41.7 \\
 & \sys{} & \textbf{74.8} & \textbf{38.8} & \textbf{51.1} & \textbf{8.0} & \textbf{0.0} \\
\answered & \quad with oracle answers$^{\dagger}$ & \textbf{83.6} & 72.2 & 77.5 & 51.6 & 0.0 \\
\addlinespace[1.5pt]
MedGemma-27B & Direct & 0.3 & 0.2 & 0.2 & 0.0 & 39.3 \\
 & RAG & 45.2 & 32.0 & 37.4 & 3.5 & 37.8 \\
 & \sys{} & \textbf{77.7} & \textbf{49.4} & \textbf{60.4} & \textbf{20.6} & \textbf{0.0} \\
\answered & \quad with oracle answers$^{\dagger}$ & 82.9 & 67.9 & 74.7 & 50.7 & 0.0 \\
\addlinespace[1.5pt]
Nemotron-3.5-120B & Direct & 51.7 & 34.6 & 41.5 & 9.6 & 23.0 \\
 & RAG & \textbf{76.7} & 36.7 & 49.6 & 3.8 & 36.9 \\
 & \sys{} & 75.4 & \textbf{73.8} & \textbf{74.6} & \textbf{41.1} & \textbf{0.0} \\
\answered & \quad with oracle answers$^{\dagger}$ & 78.8 & \textbf{87.5} & \textbf{82.9} & \textbf{71.2} & 0.0 \\
\bottomrule
\end{tabular}
\caption{Results on the 1{,}965 held-out test notes (\%) against billed codes: precision, recall, and F1 are micro-averaged over per-note code sets; full coverage and rule violations are shares of notes (\S\ref{sec:setup}; \textit{Rule violations}: lower is better). Bold: best system per model and, in shaded rows, best model. Shaded rows: codes \sys{} returns once an oracle answers its questions, without another model call. $^{\dagger}$Oracle answers derived from the billed codes, not from clinicians (Appendix~\ref{app:interaction}).}
\label{tab:main}
\end{table*}

We evaluate \sys{} on real notes against direct prompting and a retrieval baseline built from the same guidelines.

\subsection{Experimental Setup}
\label{sec:setup}
\paragraph{Dataset.}
We use 2{,}458 operative and procedure notes from Jefferson Health neurological surgery whose billed procedures fall within the graph's scope, under a quality improvement approval of the Thomas Jefferson University IRB (iRISID-2026-1887), processed only on institutional servers. A note-level split stratified by the most frequent billed code gives 493 development and 1{,}965 held-out test notes (5{,}905 billed codes, 54 distinct); the graph and prompts were developed on the development notes only. All results compare with the codes billed by certified coders.

\paragraph{Open-weight LLMs and baselines.}
Because notes may not leave the institution, we use four open-weight models served with vLLM on one NVIDIA H100: gpt-oss-120B \citep{openai2025gptoss}, Qwen3-32B \citep{yang2025qwen3}, MedGemma-27B \citep{sellergren2025medgemma}, and Nemotron-3.5-120B (12B active; \citealp{nvidia2026nemotron}), the first and last released for agentic tool use. Each model is also run with \emph{direct prompting} (note and coding instructions) and \emph{retrieval augmentation} (RAG), which adds the ten graph entries ranked highest by BM25, so RAG and \sys{} share the same guideline content (settings in Appendix~\ref{app:setup}).

\paragraph{Metrics.}
We report micro precision, recall, and F1 over each note's set of CPT codes (ignoring units and modifiers); \emph{full coverage}, the share of notes whose output contains every billed code (rather than exact match, since coders also omit codes, \citealp{searle2020silver}, and precision already counts extra ones); and \emph{rule violations}, the share of notes whose output breaks an encoded hard rule (an NCCI indicator-0 pair, an add-on without its primary, or units above the MUE limit). F1 differences carry 95\% paired note-bootstrap intervals (2{,}000 resamples), computed before rounding.

\subsection{Results}
\label{sec:results}
\paragraph{Comparison with direct prompting.}
Coding from the note alone, the models reach 0.2 to 41.5 F1 and break a hard rule in 11 to 39\% of notes (Table~\ref{tab:main}). \sys{} lifts every model to 51.1--74.6 F1, a gain of 33 to 60 points, with no rule violations.

\paragraph{Comparison with retrieval.}
Retrieval is the better baseline (37--50 F1), yet \sys{} improves F1 for every model: by 3.9 points for Qwen3 (95\% CI 2.3--5.8), 11.4 for gpt-oss (10.0--12.8), 22.9 for MedGemma (21.3--24.5), and 25.0 for Nemotron (23.8--26.2). It is more precise for three models and within 1.3 points for Nemotron, while recall rises by up to 2$\times$ and full coverage by 2--11$\times$. Retrieval does not make the rules stick: RAG breaks a hard rule in 37 to 42\% of notes, mostly unit limits, whereas \sys{} enforces every encoded rule by construction (Appendix~\ref{app:formal}).

\paragraph{Oracle answers.}
Many deciding facts remain unresolved after reading, whether absent from the note or missed, and \sys{} asks about them instead of guessing. To measure what its questions can recover, an oracle answers them with the choice that best matches the billed codes, with no clinician in the loop (Appendix~\ref{app:interaction}). With its questions answered this way (1.2 to 5.2 per note on average), F1 rises by a further 8 to 26 points, to 74.4--82.9, and the output includes every billed code for 51 to 71\% of notes, against at most 4\% for RAG; the strongest navigator needs the fewest questions. These rows show what answering can add, not clinician performance.

\paragraph{Navigation analysis.}
To test our hypothesis (\S\ref{sec:intro}), we score each (note, billed family) pair for \emph{reach} (the output contains some member of the family) and, if reached, \emph{within-family accuracy} (the output's members equal the billed ones). Within-family accuracy is uniformly high (89.5--95.6\%), since the executor decides it, whereas reach ranges from 40.7\% (Qwen3) to 75.6\% (Nemotron). The two models released for agentic tool use reach the most families, Nemotron followed by gpt-oss (58.5\%). Models thus differ mainly in reach, which requires navigating to the family and recording its facts, consistent with our hypothesis that navigation is the main lever and suggesting that advances in agentic LLMs carry over; the evidence is correlational, as the models also differ in size and training (Appendix~\ref{app:diagnostics}).

\section{Conclusion}
\label{sec:conclusion}
\sys{} grounds LLM reasoning in an executable knowledge graph: the model navigates and quotes, a deterministic executor decides, and the surgeon resolves what the note leaves out.
On real neurosurgical notes it improves every open-weight model over direct prompting and retrieval augmentation without breaking an encoded rule, and best with a model built for agentic tool use, and a guideline update means recompiling the graph rather than retraining a model.
Deployment at Jefferson Health neurosurgery will add local validation, coder review, and a clinician usability study.

\paragraph{Acknowledgments.} We thank Zhe Chen and Nabila Shawki for help obtaining the data. Claude assisted in drafting the graph and interface and in polishing the text; the authors reviewed all outputs and take full responsibility.

\section*{Ethics and Broader Impact}
\paragraph{Limitations.}
Our evaluation covers neurosurgical notes from one institution; extending \sys{} to other specialties means compiling their guidelines into the graph, which the compiler's checks make systematic but not automatic. Modifiers other than the distinct-service override are outside the current scope.

\paragraph{Ethics.}
The study was approved as a quality improvement project by the Thomas Jefferson University IRB (iRISID-2026-1887); the models ran on institutional servers, and no notes are released. \sys{} recommends codes for review by certified coders and never submits claims; its effect on automation bias has not been evaluated.

\clearpage
\appendix
\section{Executor Semantics and Guarantees}
\label{app:formal}

\paragraph{Build-time checks.}
Over facet assignments $\alpha$, with add-ons $\mathcal{A}$ and exclusions $\mathcal{X}$, the compiler requires
\begin{align}
&\forall c\neq c'\in C_F:\ \nexists\alpha:\ \varphi_c(\alpha)\wedge\varphi_{c'}(\alpha), \label{eq:exclusive}\\
&\forall c\in C_F:\ \exists\alpha:\ \varphi_c(\alpha), \label{eq:reachable}\\
&\forall a\in\mathcal{A}:\exists b\in\mathrm{prim}(a):\mathrm{reach}(b)\wedge(a,b)\notin\mathcal{X}, \label{eq:addon}
\end{align}
so siblings are mutually exclusive, every code is reachable, and every add-on has an admissible primary. Eqs.~\ref{eq:exclusive}--\ref{eq:reachable} are checked by enumerating each family's distinguishing facet values (categories and points around numeric thresholds), and Eq.~\ref{eq:addon} against the add-on, exclusion, and NCCI rules; dangling references are errors, and uncovered assignments are reported as gaps.

\paragraph{Fact resolution.}
Each facet $\phi$ has a domain $V_\phi$ and a silence default $\delta_\phi\in V_\phi\cup\{\bot\}$, where $\bot$ means unknown. With $f_i(\phi)=(v,o)$ the recorded fact and $O^{+}=\{\text{quote},\text{answer},\text{rule}\}$,
\begin{equation}
\alpha_i(\phi)=\begin{cases}
v & \text{if } f_i(\phi)=(v,o),\ o\in O^{+},\\
\delta_\phi & \text{otherwise}.
\end{cases}
\label{eq:resolve}
\end{equation}
A test $\psi=(\phi\in\rho)$, $\rho\subseteq V_\phi$, is $\mathsf{U}$ if $\alpha(\phi)=\bot$ and otherwise $\mathsf{T}$ or $\mathsf{F}$; conditions $\varphi_c=\bigwedge_j\psi_{c,j}$ and derived facets (disjunctions of tests) use Kleene logic. Each family of a performed instance then has one outcome:
\begin{equation}
\mathrm{out}_F(\alpha_i)=\begin{cases}
c & T_F=\{c\},\ U_F=\emptyset,\\
\text{ask, Eq.~\ref{eq:question}} & U_F\neq\emptyset,\\
\text{refer} & T_F=U_F=\emptyset.
\end{cases}
\label{eq:outcome}
\end{equation}
Referrals go to the coder; $|T_F|\geq2$ is excluded by Eq.~\ref{eq:exclusive}.

\paragraph{Family decisions are stable under answers.}
Let $\mathsf{U}\sqsubseteq\mathsf{T},\mathsf{F}$, and $\alpha\sqsubseteq\alpha'$ if $\alpha'$ agrees with $\alpha$ wherever $\alpha(\phi)\neq\bot$.

\smallskip\noindent\textit{Proposition 1.} If $\alpha\sqsubseteq\alpha'$, then $\llbracket\varphi_c\rrbracket(\alpha)\sqsubseteq\llbracket\varphi_c\rrbracket(\alpha')$ for every $c$, so a decided family keeps its code.

\smallskip\noindent\textit{Proof.} Tests are monotone by definition, Kleene $\wedge$ and $\vee$ are monotone, and monotone maps compose; if $T_F=\{c\}$ and $U_F=\emptyset$, every member is maximal ($\mathsf{T}$ or $\mathsf{F}$).\hfill$\square$

\smallskip\noindent Questions target only facets with $\alpha_i(\phi)=\bot$, so an answer refines $\alpha_i$: it can close a family but not change its code. This holds per instance before rule enforcement, so rules may still remove the code; marking a procedure not performed or correcting a known fact is not a refinement.

\paragraph{Determinism and termination.}
\textit{Proposition 2.} The output is a function of $\mathcal{G}$, the facts, and the answers, and rule enforcement ends within $|Y_0|+1$ passes.

\smallskip\noindent\textit{Proof.} Evaluation is deterministic, Eq.~\ref{eq:question} breaks ties by facet identifier, and rules apply in a fixed order. A pass that changes $Y_k$ removes a line and none adds one; units are only capped.\hfill$\square$

\smallskip\noindent Both concern executing the encoded rules, not whether facts are entailed by the note or the graph matches the guidelines.

\begin{table}[h]
\centering\footnotesize
\setlength{\tabcolsep}{4pt}
\begin{tabular}{@{}lp{0.79\columnwidth}@{}}
\toprule
\textit{Action} & \textit{Contract} \\
\midrule
\textsf{open} & Read the root, a domain, or a concept. \\
\textsf{start} & Record a concept, status, and located quote. \\
\textsf{facets} & Return the instance's unresolved facets. \\
\textsf{submit} & Validate a value and quote, or record it as missing. \\
\textsf{search} & Retrieve sentences matching query words. \\
\textsf{link} & Locate a step quote; add no fact or code. \\
\textsf{finish} & Check coverage; record located outside-scope quotes. \\
\bottomrule
\end{tabular}
\caption{Agent actions $\mathcal{T}$ (\S\ref{sec:agent}); identifiers are grammar-constrained and facet values checked at runtime.}
\label{tab:tools}
\end{table}

\section{Implementation and Release}
\label{sec:serving}
A FastAPI service streams runs to the React interface as typed events. Answers and what-if changes re-execute stored facts without a model call. Any OpenAI-compatible endpoint or hosted API works, with user keys held only for the session; the audit log stores hashes, versions, codes, and timing, never note text, while an exported audit packet contains evidence passages. The release includes the package, interface, Dockerfile, and a small subgraph with three synthetic demo cases that the online demo runs in the browser; \texttt{mednav build-kb} compiles a user's own graph.

\section{Experimental Setup}
\label{app:setup}
\paragraph{Data.}
Notes are split 80/20 (test/development, fixed seed), stratified by most frequent billed code; patients may span both sets. Billed codes are not adjudicated, and metrics ignore units.

\paragraph{Models.}
Nemotron uses NVIDIA's NVFP4 release; gpt-oss and Nemotron reason at medium effort, Qwen3 in thinking mode, and MedGemma without reasoning. Output is capped at 12k--16k tokens per step, and \sys{} at 15 actions per procedure and 60 per note.

\paragraph{Baselines.}
Both return codes, units, and quotes as JSON; RAG adds the top ten graph entries by BM25. Outputs are decoded under a JSON schema and every run completed, so the low direct scores reflect the codes returned, not formatting; Nemotron reaches 41.5 F1 under the same prompt.

\paragraph{Oracle answers.}
\label{app:interaction}
Each open question is answered from the billing record with the choice that maximizes billed true minus false positives (counts 1--6), or by marking the procedure not performed if strictly better; the executor re-runs for up to 12 rounds.

\section{Interaction Cost and Note-Level Accuracy}
\label{app:diagnostics}
Questions per note range from 1.2 to 5.2 (Figure~\ref{fig:cost}a). Reach and within-family accuracy (\S\ref{sec:results}) are scored per (note, billed family) pair, so they do not multiply to code-level recall; Nemotron exhausts its step budget on 9 notes, the other models on 130 to 295. Analysis takes minutes rather than RAG's seconds (Figure~\ref{fig:cost}b), suiting coding ahead of review; answers take milliseconds. \sys{}'s mean per-note F1 is 55.3/47.2/56.7/72.2 and its recall averaged over the 54 billed code types 40.2/37.5/39.9/53.6 (gpt-oss/Qwen3/MedGemma/Nemotron).

\pgfplotsset{mnplot/.style={width=\columnwidth, symbolic x coords={gpt-oss,Qwen3,MedGemma,Nemotron}, xtick=data,
  enlarge x limits=0.16, clip=false, axis lines*=left, tick label style={font=\scriptsize}, ylabel style={font=\scriptsize},
  legend style={font=\scriptsize, draw=none, fill=none, at={(1,1.0)}, anchor=south east, legend columns=-1,
  /tikz/every even column/.append style={column sep=5pt}}},
  mnlab/.style={nodes near coords, nodes near coords style={font=\tiny, /pgf/number format/fixed, /pgf/number format/fixed zerofill, /pgf/number format/precision=1}}}

\begin{figure}[h]
\centering
\begin{tikzpicture}
\begin{axis}[mnplot, mnlab, name=qa, ybar=2.5pt, height=3.1cm, bar width=8pt, area legend,
  ymin=0, ymax=6.8, ytick={0,2,4,6}, ylabel={per note}]
\addplot[fill=mnaccent, draw=none] coordinates {(gpt-oss,4.71) (Qwen3,2.61) (MedGemma,5.22) (Nemotron,1.18)};
\addplot[fill=mnaccent!35, draw=none] coordinates {(gpt-oss,5.25) (Qwen3,3.42) (MedGemma,3.73) (Nemotron,1.65)};
\legend{questions, answer events}
\node[font=\scriptsize\bfseries, anchor=south west] at (rel axis cs:0,1.0) {(a)};
\end{axis}
\begin{axis}[mnplot, at={(qa.south west)}, anchor=north west, yshift=-1.25cm, height=3.3cm,
  ymode=log, ymin=0.08, ymax=120, ytick={0.1,1,10,100}, yticklabels={0.1,1,10,100}, ylabel={min per note}]
\addplot[only marks, mark=square*, mark size=2pt, color=mnaccent,
  error bars/.cd, y dir=plus, y explicit, error bar style={mnaccent}]
  coordinates {(gpt-oss,6.6) +- (0,5.7) (Qwen3,27.7) +- (0,39.5) (MedGemma,11.9) +- (0,11.9) (Nemotron,8.1) +- (0,6.0)};
\addplot[only marks, mark=*, mark size=2pt, color=gray]
  coordinates {(gpt-oss,0.283) (Qwen3,0.633) (MedGemma,0.133) (Nemotron,0.367)};
\legend{{\sys{} (median, 90th pct.)}, {RAG (median)}}
\node[font=\scriptsize\bfseries, anchor=south west] at (rel axis cs:0,1.0) {(b)};
\node[font=\tiny, anchor=west, text=mnaccent] at (axis cs:gpt-oss,6.6) {\,6.6};
\node[font=\tiny, anchor=west, text=mnaccent] at (axis cs:Qwen3,27.7) {\,27.7};
\node[font=\tiny, anchor=west, text=mnaccent] at (axis cs:MedGemma,11.9) {\,11.9};
\node[font=\tiny, anchor=west, text=mnaccent] at (axis cs:Nemotron,8.1) {\,8.1};
\node[font=\tiny, anchor=west, text=gray] at (axis cs:gpt-oss,0.283) {\,17\,s};
\node[font=\tiny, anchor=west, text=gray] at (axis cs:Qwen3,0.633) {\,38\,s};
\node[font=\tiny, anchor=west, text=gray] at (axis cs:MedGemma,0.133) {\,8\,s};
\node[font=\tiny, anchor=west, text=gray] at (axis cs:Nemotron,0.367) {\,22\,s};
\end{axis}
\end{tikzpicture}
\caption{Cost per note. (a) Questions before any answer, and oracle answer events (including follow-ups; not clinician time). (b) Runtime of the initial analysis, log scale; timings descriptive, hardware and concurrency not controlled.}
\label{fig:cost}
\end{figure}
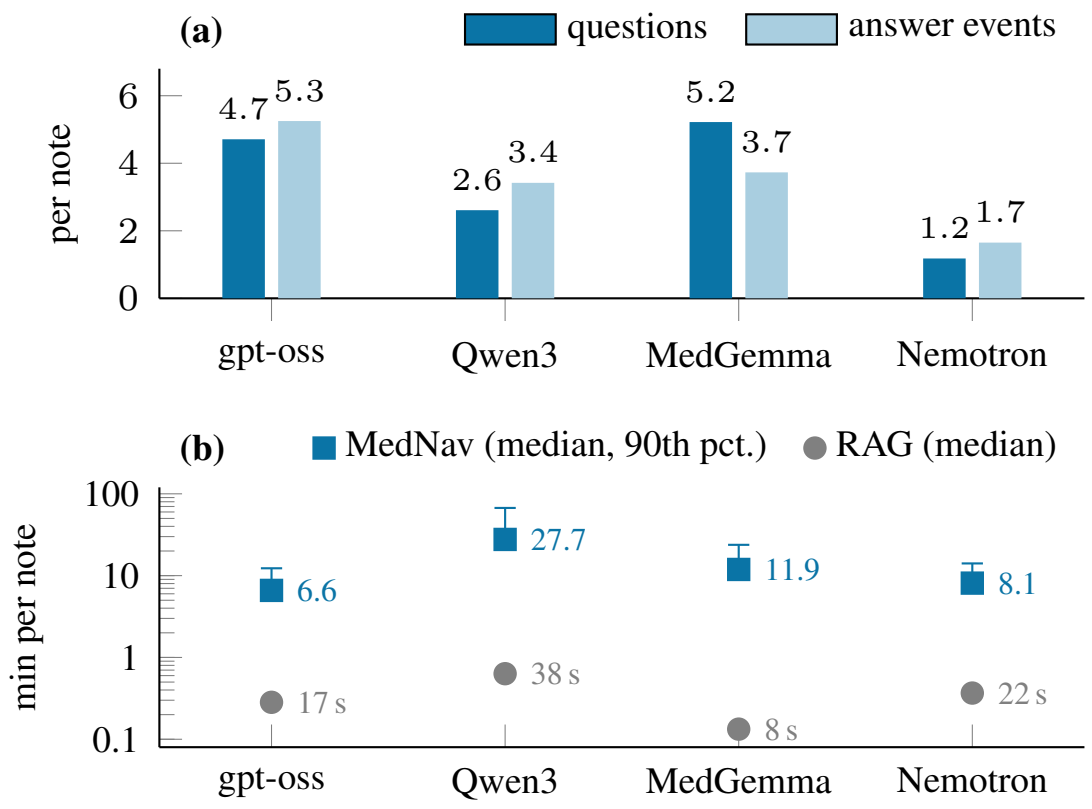

\section{Prompts}
\label{app:prompts}
\newcommand{\act}[1]{\texttt{#1}}
\newtcolorbox{promptbox}[1]{enhanced, breakable, colback=black!4, colframe=mnaccent!80!black, boxrule=0.4pt, arc=1.5pt,
  title={#1}, coltitle=white, colbacktitle=mnaccent!80!black, fonttitle=\scriptsize\sffamily\bfseries, fontupper=\footnotesize,
  left=4pt, right=4pt, top=2.5pt, bottom=2.5pt, toptitle=1.2pt, bottomtitle=1.2pt, before skip=4pt, after skip=7pt,
  parbox=false, before upper={\setlength{\parindent}{0pt}\setlength{\parskip}{1.5pt}}}
\newcommand{\actitem}[2]{\par\hangindent=0.9em\hangafter=1 \act{#1}: #2}
\paragraph{Navigation agent.} The system prompt is followed by the list of graph domains.
\begin{promptbox}{System prompt: navigation agent}
You are the reader in a procedure-coding system. You read an operative or procedure note and navigate a graph built from coding guidelines. You never name or choose a code: a separate program decides the codes from the facts you submit.

Each turn, return exactly one action:
\actitem{open\_node(node)}{read a domain or a procedure concept (``root'' lists the domains).}
\actitem{start\_procedure(concept, status, quote)}{record one procedure instance this note documents, with a verbatim quote. Status: performed (done by the operating surgeon in this operation), aborted, planned (not done), or other\_surgeon. Do not record procedures from the patient's history. If the same procedure is done more than once (for example on several vessels or sides), start one instance each.}
\actitem{get\_facets(pid)}{list the facts that still decide the codes of that procedure.}
\actitem{submit\_fact(pid, facet, value, quote)}{one fact with a verbatim quote from the note that states it. If the note does not state it, submit the value ``not\_documented''. Never guess.}
\actitem{link(pid, quote)}{attach a sentence that is a step of a procedure you already recorded (for example vascular access, catheter navigation, contrast injection, closure, positioning) to that procedure.}
\actitem{search\_note(query)}{find sentences that contain words.}
\actitem{finish(outside\_guideline)}{end, listing quotes of operative actions that no concept in the graph covers.}

Start a procedure only for a distinct service the note documents as done. Steps of a procedure are not separate procedures: link them to it. Every operative action in the note must end up recorded as a procedure, linked to one, or listed as outside the guideline. Never start a procedure just to account for a sentence. Quotes must be copied from the note exactly.
\end{promptbox}

\paragraph{Baselines.} Direct prompting uses the system prompt below; RAG appends ``Guideline entries that may be relevant:'' and the ten entries, each giving the code, its descriptor, clinical description, and coding tips. The note follows in the user turn.
\begin{promptbox}{System prompt: direct prompting and RAG}
You are a certified procedural coder. Read the operative or procedure note and report the CPT codes the operating surgeon bills for this encounter: procedure codes only (no evaluation and management, anesthesia, pathology, facility or ICD-10 codes; no modifiers). Report each code once with its number of units, and quote verbatim the sentence of the note that supports it. Report only what the note documents as performed by the operating surgeon in this operation; do not report planned, aborted or prior procedures. Return an empty list if no procedure code applies.
\end{promptbox}

\end{document}